\RequirePackage{iftex}
\ifPDFTeX\pdfoutput=1\fi
\PassOptionsToPackage{dvipsnames,table}{xcolor}
\PassOptionsToPackage{section}{placeins}
\documentclass[]{style}

\titlecardtrue

\title{Fast Decisions Like Jev: Dissecting System One Modeling for Multimodal Medical Reasoning}

\toplogo[trim=12.23bp 12.38bp 18.98bp 12.23bp, clip]{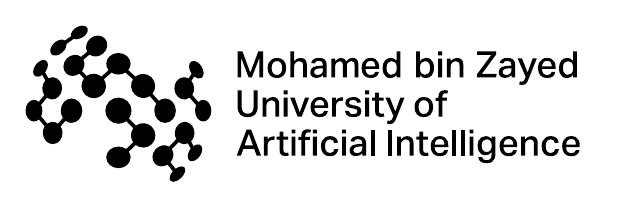}

\author[1]{Raza Imam}
\author[2]{Dwarikanath Mahapatra}
\author[1]{Mohammad Yaqub}

\affiliation[1]{BioMedIA, MBZUAI}
\affiliation[2]{Khalifa University}

\metadata[Project Page]{\href{https://razaimam45.github.io/sysone-med/}{\nolinkurl{razaimam45.github.io/sysone-med/}}}
\metadata[GitHub]{\href{https://github.com/razaimam45/sysone-med/}{\nolinkurl{github.com/razaimam45/sysone-med/}}}

\usepackage[dvipsnames,table]{xcolor}
\usepackage{amsmath}
\usepackage{amssymb}
\usepackage{array}
\usepackage{longtable}
\usepackage{float}
\usepackage{pdflscape}
\usepackage{enumitem}
\usepackage{xspace}
\usepackage{tikz}
\usepackage{fontawesome5}

\newsavebox\fittobox
\newcommand{\fitto}[2]{\sbox\fittobox{#2}\ifdim\wd\fittobox>#1\resizebox{#1}{!}{\usebox\fittobox}\else\usebox\fittobox\fi}
\definecolor{tabF4867C}{HTML}{F4867C}
\definecolor{tabF7AE85}{HTML}{F7AE85}
\definecolor{tabF9D38B}{HTML}{F9D38B}
\definecolor{tabE6EE8E}{HTML}{E6EE8E}
\definecolor{tabBDE69A}{HTML}{BDE69A}
\definecolor{tab86DCA1}{HTML}{86DCA1}
\definecolor{tab53C98C}{HTML}{53C98C}
\definecolor{grp1F8AFF}{HTML}{1F8AFF}
\definecolor{grp986BF6}{HTML}{986BF6}
\definecolor{grpD152BB}{HTML}{D152BB}
\definecolor{grpEC4764}{HTML}{EC4764}
\definecolor{grpFF8506}{HTML}{FF8506}
\definecolor{grpF2CB04}{HTML}{F2CB04}
\definecolor{grp59AA03}{HTML}{59AA03}
\definecolor{grp00B89A}{HTML}{00B89A}
\definecolor{grp06B1CE}{HTML}{06B1CE}

\definecolor{lat0}{RGB}{246,250,253}
\definecolor{lat1}{RGB}{235,244,250}
\definecolor{lat2}{RGB}{222,237,247}
\definecolor{lat3}{RGB}{207,228,242}
\definecolor{lat4}{RGB}{190,217,236}
\definecolor{lat5}{RGB}{169,204,228}
\definecolor{lat6}{RGB}{145,190,218}

\newlist{checklist}{itemize}{1}
\setlist[checklist]{label=$\square$}

\newcolumntype{L}[1]{>{\raggedright\arraybackslash}p{#1}}

\usepackage{tikz}
\usepackage{xcolor}
\definecolor{rqblue}{HTML}{0055BE}
\definecolor{rqbg}{HTML}{E8F5FD}
\usetikzlibrary{calc,backgrounds}
\newcommand{\researchquestion}[3][]{%
\par\vspace{-6pt}%
\noindent
\begin{tikzpicture}[trim left=0pt,trim right=\linewidth]
    \node[
        anchor=north west,
        inner xsep=0pt,
        inner ysep=3.2mm,
        minimum height=12mm,
        text width=\dimexpr\linewidth-12mm\relax
    ] (rq) at (5mm,0) {%
        \textcolor{rqblue}{\textbf{#2:}}\, #3%
        \if\relax\detokenize{#1}\relax\else
          \par\vspace{3pt}{\small\textcolor{rqblue}{\textbf{TL;DR:}}\, #1}%
        \fi
    };
    \begin{scope}[on background layer]
      \path let \p1 = (rq.south) in
          [fill=rqbg]
          (0,0)
          -- (\linewidth-3mm,0)
          arc[start angle=90,end angle=0,radius=3mm]
          -- (\linewidth,\y1+3mm)
          arc[start angle=0,end angle=-90,radius=3mm]
          -- (0,\y1)
          -- cycle;
      \path let \p1 = (rq.south) in
          [draw=rqblue, line width=2.5pt] (0,0) -- (0,\y1);
    \end{scope}
\end{tikzpicture}
\par\vspace{-6pt}%
}
\abstract{
Many medical decisions are naturally bounded: selecting among diagnostic alternatives, answering structured clinical questions, or choosing among predefined findings does not require generating arbitrary text. Yet modern vision--language models (VLMs) typically approach these problems through autoregressive (AR) generation, producing an answer token by token before mapping it back to a decision. The emerging \textbf{System One} paradigm like \textbf{Typesafe's Jev} offers a different approach: when the possible outcomes are known, models can make the decision directly. However, these design choices have not been systematically disentangled for multimodal medical decision making under shared backbones, tasks, and evaluation conditions.
We present \textbf{Medical SysOne}, a controlled empirical study of this design space across seven medical QA and VQA benchmarks. Rather than treating generation and direct decision models as two endpoints, we progressively examine what is gained by removing autoregressive decoding, learning specifically for decision making, adapting the underlying model, and ultimately moving from autoregressive to non-autoregressive (NAR) decision models. We further investigate how model confidence can support selective answering and abstention at inference time.
Our study reveals that moving from generation to direct medical decisions is not a single-step improvement: choices that benefit efficiency do not necessarily produce the best predictions, and choices that improve accuracy do not always yield more reliable confidence. The resulting trade-offs also change across text and vision tasks and between AR and NAR models. These findings challenge the assumption that there is a single best route to System One medical reasoning and instead expose a set of design choices governing \emph{when generation can be removed, when decision-specific learning helps, and when a model should answer at all}.
}

\begin{document}

\maketitle

\begin{figure}[H]
    \centering
    \includegraphics[width=\linewidth]{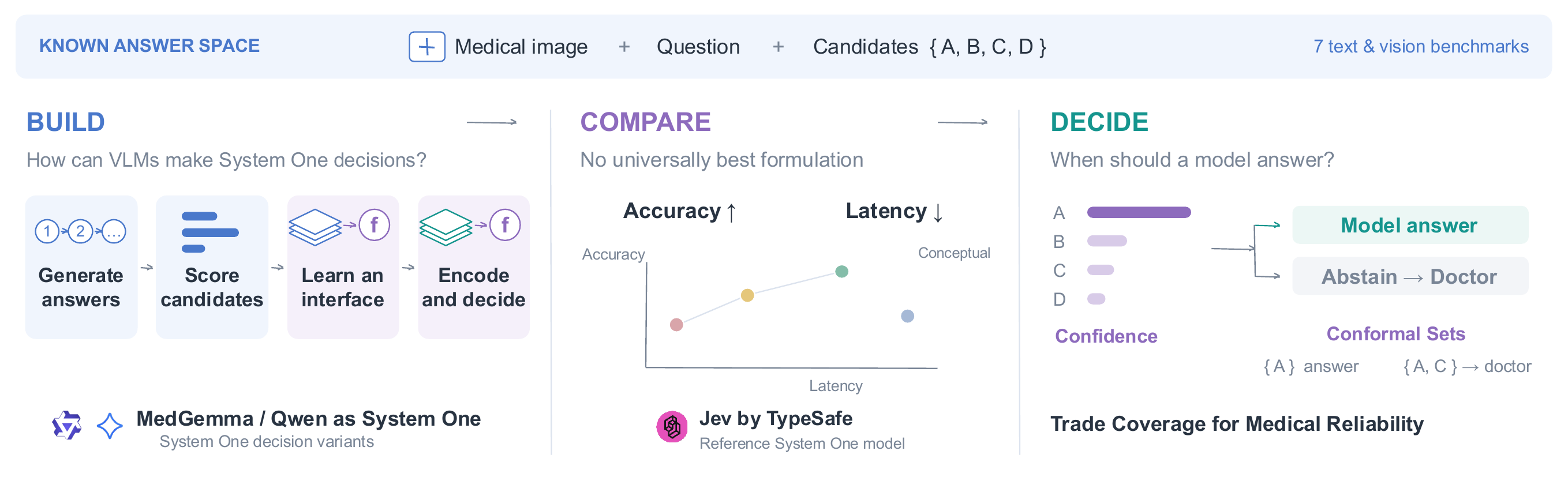}
    \vspace{-0.50cm}
    \caption{\textbf{Medical System One: from generation to reliable bounded decisions.}
    Given a known answer space, we study how medical VLMs can move from autoregressive (AR) generation to direct System One decision making. We progressively compare native candidate scoring, learned decision interfaces over AR representations, and (non-autoregressive) NAR decision models across seven text and vision benchmarks, characterizing their accuracy--efficiency trade-offs. Finally, we study post-hoc confidence and conformal policies that allow a fixed decision model to answer selectively or abstain when uncertainty is high in critical medical conditions.}
    \label{fig:teaser}
\end{figure}

\section{Introduction}
\label{sec:intro}

Many medical decisions are not open-ended generation problems. A clinician may distinguish among a predefined set of diagnoses, assign a finding to a known category, or answer a structured question whose possible outcomes are specified in advance. Medical question answering and visual question answering benchmarks often have the same structure: the evidence may be complex, but the final decision is bounded. Modern vision--language models (VLMs), however, typically approach these tasks through autoregressive (AR) generation. They encode the clinical evidence, generate an answer token by token, and only afterward recover the intended decision from the generated text. This is natural when producing a radiology report, explanation, or conversational response, but less obviously necessary when the required output is simply one choice from a known set. For bounded medical reasoning, this raises a basic question: \emph{how much of the generative machinery is actually needed to make the decision?}

\textbf{From language generation to System One decisions.}
The emerging System One view provides an alternative: instead of expressing every prediction through generated language, a model can expose a direct probabilistic decision over the available outcomes. Jev formalized this interface explicitly~\citep{almeida2026jev}, while related approaches illustrate several ways such decisions can be realized. Candidate likelihoods can be read directly from an existing AR model~\citep{castro2026jevify,patil2026jevify}; a decision mechanism can be learned over causal representations~\citep{palmer2026kev,ma2026medjev}; or the decision model itself can be built around non-autoregressive (NAR) representations like aya~\citep{nandhakishor2026laya}. These possibilities suggest a progression from \emph{generating an answer} toward \emph{scoring, learning, and directly predicting a decision}. They do not, however, constitute a controlled progression: removing arbitrary decoding and parsing, introducing decision heads, and changing the backbone can occur simultaneously. Consequently, an improvement attributed broadly to ``System One'' may arise from very different design choices.

\textbf{Medicine makes these distinctions consequential.}
For a medical assistant, the desirable model is not simply the one that produces an answer fastest. A useful decision should preserve predictive quality, expose meaningful uncertainty, and depend on the clinical evidence it is intended to interpret. These requirements can conflict. Eliminating sequential decoding may reduce inference cost without changing the underlying reasoning; learning specifically for the decision may improve discrimination while altering confidence; and a faster NAR model may exhibit different strengths across textual and visual tasks. Moreover, a confident medical prediction is not necessarily a trustworthy one. When uncertainty is substantial, an appropriate system behavior may be to defer the case rather than force a single answer---for example, reserving ambiguous findings for additional computation or clinical review. Direct probabilistic decisions therefore matter not only as a computational alternative to generation but also as an interface through which reliability can be examined and acted upon.

\textbf{Medical SysOne.}
We present \textbf{Medical SysOne}, a controlled empirical study of how bounded System One decisions should be constructed and used for medical reasoning. Across seven text and vision medical benchmarks, we follow the progression from conventional AR generation to native candidate scoring, learned decisions over AR representations, and candidate-conditioned NAR models (Fig.~\ref{fig:decision_formulations}). We distinguish matched comparisons that isolate individual design choices from broader complete-system comparisons, asking what is gained by removing sequential decoding, learning specifically for bounded decisions, adapting the underlying model, and moving from AR to NAR formulations. We characterize these choices not only by predictive performance and efficiency, but also by their uncertainty, error patterns, and dependence on visual evidence. Importantly, direct decision models expose a probability distribution over the candidate space, making uncertainty part of the decision interface itself. This naturally extends our study from \emph{how a medical decision should be produced} to \emph{how reliably it can be acted upon}: we examine whether confidence can distinguish decisions that should be accepted from those better deferred, and how conformal prediction can represent ambiguity when a single answer is not sufficiently supported.

These goals combined lead us to four research questions:
\textbf{[RQ1]} What is gained by replacing autoregressive answer generation with direct candidate scoring?
\textbf{[RQ2]} When does learning specifically for the decision improve upon native candidate likelihoods, and what further changes with model adaptation?
\textbf{[RQ3]} How do autoregressive and non-autoregressive decision models differ across medical text and vision tasks, and where do their trade-offs emerge?
\textbf{[RQ4]} Given a fixed decision model, how can post-hoc confidence and conformal policies determine when to answer and when to defer?

Our contributions are:
\begin{itemize}

\item \textbf{A controlled view of the Medical System One design space.}
We organize bounded medical decision making as a progression from AR generation to direct candidate scoring, learned AR decisions, and NAR decision modeling, while explicitly separating matched comparisons from broader complete-system comparisons.

\item \textbf{A multimodal empirical characterization beyond headline accuracy.}
Across seven medical QA and VQA benchmarks, we examine how these choices affect predictive behavior, uncertainty, inference efficiency, error overlap, and dependence on visual evidence, revealing trade-offs that a single aggregate score cannot capture.

\item \textbf{From building decisions to deciding when to answer.}
We extend the study from model formulation to inference policy, evaluating confidence-based and conformal predictions to characterize how fixed medical decision models can trade coverage for more selective predictions and defer uncertain cases.

\end{itemize}

\section{Related Work}
\label{sec:related}

\textbf{From medical generation to direct decisions.}
Medical vision--language models (VLMs) commonly inherit the autoregressive (AR) interface of general-purpose language models, generating answers from textual and visual evidence~\citep{sellergren2025medgemma,sellergren2026medgemma15}. Yet many medical QA and VQA tasks have predefined answer spaces, where generation is only one way to express the final decision. Earlier medical VQA work explored candidate-conditioned prediction, such as Q2ATransformer's learnable answer queries over image--question representations~\citep{liu2023q2atransformer}. More recently, Visual Jev compared native probability readout with a learned typed head for vision~\citep{yu2026visualjev}, while biomedical System One models have been explored with text encoders~\citep{deka2026retrieval}. These developments establish direct prediction across vision and medicine, but its design trade-offs remain less understood for multimodal medical reasoning.

\textbf{System One as a decision-modeling design space.}
Jev makes this distinction explicit by exposing structured probabilities over allowed alternatives~\citep{almeida2026jev}. Subsequent approaches obtain such decisions through native AR likelihoods, learned decision interfaces, or non-autoregressive (NAR) representations~\citep{castro2026jevify,patil2026jevify,palmer2026kev,ma2026medjev,nandhakishor2026laya, nandha2026vegaml}. A recent surge of such studies have begun disentangling these choices: Visual Jev contrasts native and learned readouts~\citep{yu2026visualjev}, while \citep{rafe2026benchmarking} compare decision models with option-likelihood language models and trained classifiers under matched requests. An early evidence audit further suggests that efficiency benefits are clearer than a general accuracy advantage attributable to typed readout alone~\citep{tang2026typed}. Together, this literature positions System One as a design space rather than a single architecture. We extend this view to shared medical QA/VQA tasks across two AR VLM families, separating controlled within-backbone contrasts from the broader AR--NAR system comparison.

\textbf{From direct decisions to decision reliability.}
Direct decisions also expose a probability distribution over candidates, making uncertainty part of the decision interface. Calibration measures agreement between confidence and correctness~\citep{guo2017calibration}, while selective prediction uses uncertainty to retain or defer decisions~\citep{geifman2017selective,geifman2019selectivenet}; recent System One evaluations likewise reveal differences in confidence-gated behavior~\citep{rafe2026benchmarking,tang2026typed}. Conformal prediction provides a complementary mechanism by constructing prediction sets with marginal coverage guarantees under exchangeability~\citep{vovk2005algorithmic}. We therefore connect how a medical decision distribution is constructed with how useful its uncertainty is afterward---asking not only which candidate is selected, but whether uncertain cases can be identified for deferral.

\section{A Unified View of Bounded Decision Making}
\label{sec:method}

\subsection{Bounded Decisions and Design Formulations}

\textbf{Problem setup.}
Let $x=(q,I)$ denote the available evidence, where $q$ is a medical question and $I$ is an optional image, and let
$A=\{a_1,\ldots,a_K\}$ denote the candidate answer set. The task is to select one candidate
$\hat{a}\in A$. Unlike open-ended generation, the output space is therefore known before inference.
We study four ways of turning the same bounded problem into a model decision, differing in
\emph{how candidate evidence is obtained} and \emph{whether the decision interface itself is learned}.

\textbf{Autoregressive generation (AR-Gen).}
The conventional formulation retains the generative interface of the VLM. Given the evidence and
candidate set, an autoregressive model produces a token sequence $y_{1:T}$ and the resulting text
is parsed into one of the allowed candidates:
\begin{equation}
y_{1:T}=\mathrm{decode}_{\mathrm{AR}}(x,A),
\qquad
\hat{a}=\mathrm{parse}(y_{1:T}).
\label{eq:argen}
\end{equation}
Our implementation uses greedy decoding with at most 32 new tokens. A generated response that
cannot be mapped to an allowed label is counted as incorrect. AR-Gen therefore solves the bounded
decision indirectly: the model first constructs a sequence and the evaluator subsequently recovers
the decision from it.

\begin{figure}[t]
\centering
\includegraphics[width=\linewidth]{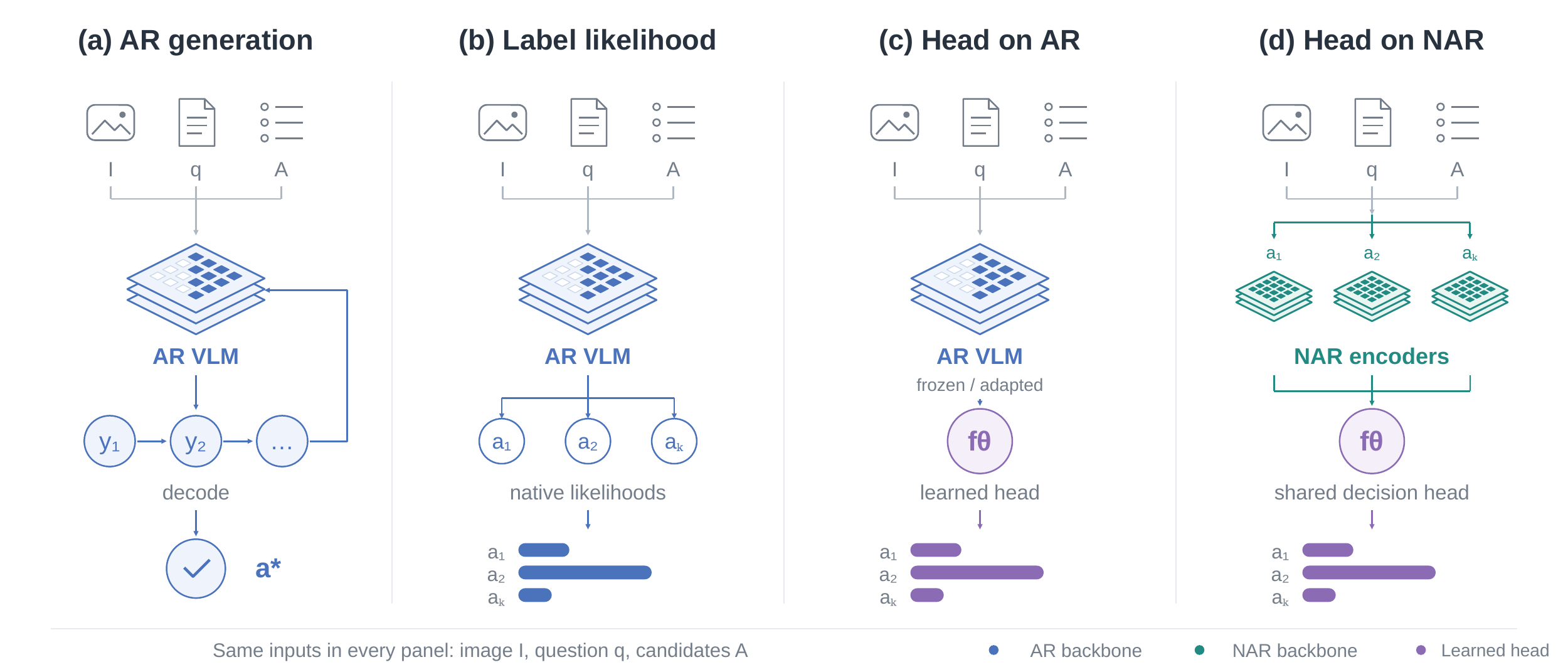}
\caption{\textbf{Four formulations for bounded medical decisions.}
AR-Gen produces the decision through sequential answer generation; AR-LL reads native candidate
likelihoods from the same AR model; AR-Head/AR-Adapt learn a direct decision interface over AR
representations; and NAR-Med learns the decision over candidate-conditioned NAR representations.}
\label{fig:decision_formulations}
\end{figure}

\textbf{Native label-likelihood scoring (AR-LL).}
The first step toward a direct decision removes the output decoding loop while retaining the same
AR model and prompt. Let $\ell_i$ be the rendered single-token label associated with candidate
$a_i$. Instead of continuing generation, AR-LL reads the model's first-step probability mass
assigned to each candidate label:
\begin{equation}
s_i=\sum_{v:\,\mathrm{norm}(\mathrm{decode}(v))=\ell_i}
P_{\mathrm{AR}}(v\mid x,A),
\qquad
p_{\bot}=1-\sum_{i=1}^{K}s_i .
\label{eq:arll}
\end{equation}
The prediction is the highest-probability valid candidate unless the residual invalid mass
$p_{\bot}$ is largest, in which case the decision is counted as incorrect. The evaluator normalizes
decoded vocabulary tokens by stripping whitespace and lowercasing before matching them to the
rendered labels. Because AR-Gen and AR-LL use the same underlying VLM and rendered prompt, their
comparison isolates the practical effect of replacing sequential answer generation with native
candidate scoring. We evaluate single-token candidate labels; alternative verbalizations and
multi-token labels are outside the present study.

\textbf{Learned decisions over AR representations (AR-Head and AR-Adapt).}
Native likelihoods were learned for next-token prediction rather than specifically for the bounded
medical decision. We therefore next ask what changes when candidate selection itself is learned.
For every candidate, the AR backbone produces a representation $h_{\mathrm{AR}}(x,a_i)$, which a
shared decision head $f_\theta$ maps to a scalar score:
\begin{equation}
z_i=f_\theta\!\left(h_{\mathrm{AR}}(x,a_i)\right),
\qquad
p_i=
\frac{\exp(z_i)}
{\sum_{j=1}^{K}\exp(z_j)},
\qquad
\hat{a}=a_{\arg\max_i p_i}.
\label{eq:arhead}
\end{equation}
This formulation has two controlled variants. In \textbf{AR-Head}, the AR representation is frozen
and only $f_\theta$ is learned. In \textbf{AR-Adapt}, the same decision interface is retained while
the underlying representation is additionally adapted with LoRA. Their comparison therefore asks
whether adapting the representation adds value beyond learning the decision boundary itself.

\textbf{Learned decisions over NAR representations (NAR-Med).}
The final formulation asks whether direct medical decisions need a causal AR representation at all.
Inspired by Laya~\cite{nandhakishor2026laya}, NAR-Med (Laya-Med) replaces the AR backbone with candidate-conditioned non-autoregressive (NAR)
representations:
\begin{equation}
z_i=f_\theta\!\left(h_{\mathrm{NAR}}(x,a_i)\right),
\qquad
p_i=
\frac{\exp(z_i)}
{\sum_{j=1}^{K}\exp(z_j)},
\qquad
\hat{a}=a_{\arg\max_i p_i}.
\label{eq:narhead}
\end{equation}
The decision rule is intentionally analogous to Eq.~\ref{eq:arhead}; what changes is the
representation used to support it. Unlike the preceding within-backbone comparisons using MedGemma and Qwen2.5-VL, however, NAR-Med also changes the encoders, pretraining, and multimodal fusion. We therefore interpret
AR--NAR results as comparisons between complete decision systems rather than as an isolated causal
effect of autoregression.
Together, these formulations capture the recent progression toward direct System One decision making illustrated in Fig.~\ref{fig:decision_formulations}:
\[
\underbrace{\text{AR generation}}_{\text{generate}}
\;\longrightarrow\;
\underbrace{\text{AR likelihood}}_{\text{score}}
\;\longrightarrow\;
\underbrace{\text{AR + learned decision}}_{\text{learn}}
\;\longrightarrow\;
\underbrace{\text{NAR + learned decision}}_{\text{direct}}.
\]
This progression also structures our analysis: RQ1 examines removing generation, RQ2 examines
learning the decision interface and adapting its representation, and RQ3 examines the broader
AR--NAR trade-off. Importantly, moving toward direct decisions also exposes an explicit
distribution over the candidate space. We use that same distribution in RQ4 to ask not only
\emph{which answer the model selects}, but also \emph{whether its uncertainty is informative enough
to decide when that answer should be accepted or deferred}.

\subsection{Multimodal Decision Instantiations}
\label{sec:instantiations}

\textbf{AR implementations.}
We use MedGemma1.5-4B~\cite{sellergren2026medgemma15} and Qwen2.5-VL-3B~\cite{bai2025qwen25vl} to independently instantiate AR-Gen, AR-LL, AR-Head, and AR-Adapt. We deliberately focus on relatively small VLMs, since bounded decisions may not require the generative capacity of much larger models, while comparable model scales provide a more meaningful accuracy--efficiency comparison between AR and lightweight NAR (decoder-free) systems. Applying the same four configurations to two AR backbone families enables within-backbone comparisons while also testing whether the observed formulation-level behavior generalizes beyond a single VLM. AR-Head trains a 512-dimensional scoring head over frozen candidate-specific backbone representations. AR-Adapt retains the same head while adding rank-8 LoRA adapters to the language-model query, key, value, and output projections, with scaling $\alpha=16$ and dropout $0.05$~\citep{hu2022lora}.

\textbf{NAR multimodal implementation.}
NAR-Med (Laya-Med) provides a small encoder-based alternative using PubMedBERT~\citep{gu2008pubmedbert} for medical text and BiomedCLIP~\citep{zhang2023biomedclip} for medical images. Each question--candidate pair is encoded separately, while the image is encoded once and shared across candidates. Their representations are combined through a 768-dimensional fusion MLP before the shared decision head produces the candidate scores in Eq.~\ref{eq:narhead}. Rank-8 LoRA adapters are applied to both encoders. This design avoids answer-token decoding and allows us to examine whether a substantially different, lightweight NAR system can provide useful bounded medical decisions. Because it differs from both AR VLM families in more than autoregression, its results are treated as a complete-system comparison. TypeSafe's Jev provides an external System One reference point for comparison (Table~\ref{tab:cohorts}).

\begin{figure}[t]
\centering
\includegraphics[width=\linewidth]{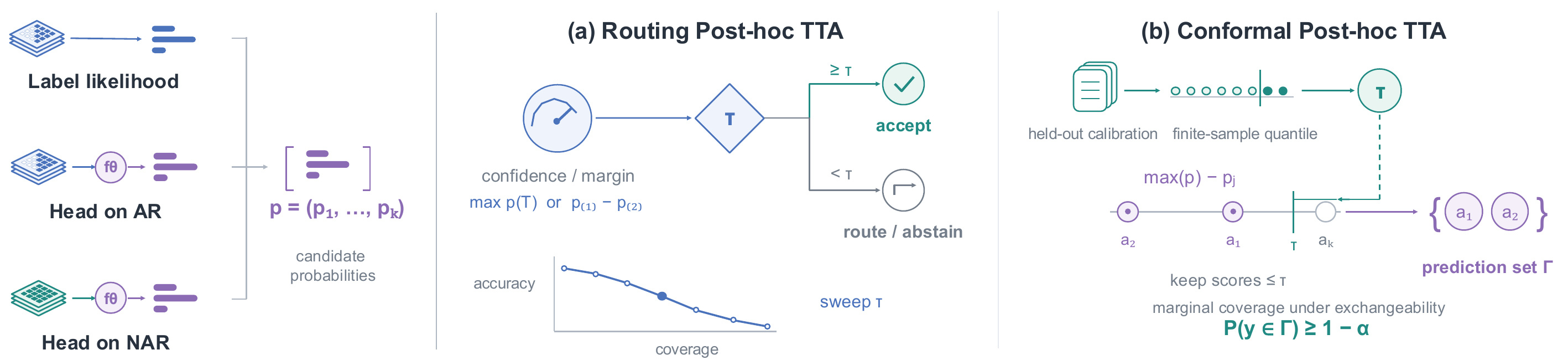}
\caption{\textbf{Post-hoc use of a fixed decision distribution.}
Confidence routing accepts predictions above a confidence threshold and defers the remainder, while conformal prediction returns a candidate set and accepts only singleton decisions. Both expose an accuracy--coverage trade-off without retraining the underlying model.}
\label{fig:posthoc_tta_final}
\end{figure}

\subsection{From Decision Probabilities to Post-hoc Policies}
\label{sec:posthoc-method}

Direct decision models return not only a predicted candidate but also a probability distribution
\begin{equation}
p(x)=\{p_1(x),\ldots,p_K(x)\},
\qquad
\hat{a}=a_{\arg\max_i p_i(x)}.
\label{eq:decisiondist}
\end{equation}
This distribution provides a natural indication of how strongly the model supports its decision. We therefore keep the trained model fixed and ask a complementary question: \emph{can its uncertainty identify medical cases on which the system should answer confidently and cases that should instead be deferred?} We study two established post-hoc policies (Fig.~\ref{fig:posthoc_tta_final}); neither changes the underlying model.

\textbf{Confidence-based routing.}
Let
%
\(
c(x)=\max_i p_i(x)
\)
%
denote the confidence of the predicted candidate. For threshold $\tau$, we accept the prediction when
\begin{equation}
c(x)\geq\tau,
\label{eq:routing}
\end{equation}
and defer it otherwise. Increasing $\tau$ makes the system more selective: fewer examples are answered, but the retained set contains only decisions receiving stronger model support. We therefore evaluate routing through the relationship between \textbf{accepted accuracy} and \textbf{coverage}, where
\begin{equation}
\mathrm{Coverage}
=
\frac{N_{\mathrm{accepted}}}{N_{\mathrm{total}}}.
\label{eq:coverage}
\end{equation}
Accuracy is computed only over the accepted examples. We sweep the confidence threshold to examine this accuracy--coverage trade-off and additionally report the reference operating point $\tau=0.7$. Deferred examples are not processed by a second model or clinician in our experiments; ``routing'' here therefore refers to the accept/defer decision rather than an evaluated end-to-end escalation pipeline.

\textbf{Conformal prediction.}
Confidence routing decides using only the probability of the top candidate. Conformal prediction instead uses held-out calibration examples to determine which candidates remain plausible for a new case. Using
\begin{equation}
s(x,y)=\max_j p_j(x)-p_y(x)
\label{eq:nonconformity}
\end{equation}
as the nonconformity score, the calibration partition determines a threshold $\hat{s}_{\alpha}$ for target error level $\alpha$. We then construct
\begin{equation}
\Gamma_\alpha(x)
=
\left\{
i:
\max_j p_j(x)-p_i(x)
\leq
\hat{s}_{\alpha}
\right\}.
\label{eq:conformalset}
\end{equation}
The resulting set may contain one or several candidate answers. A singleton set,
$\Gamma_\alpha(x)=\{i\}$, is treated as an accepted decision; a set containing multiple candidates represents unresolved ambiguity and is therefore deferred. As with confidence routing, we examine how this policy changes \textbf{accepted accuracy and coverage}. Calibration and test examples are disjoint, and conformal thresholds are computed separately for each dataset and method in the primary analysis.

These policies complete the progression of Medical SysOne: RQ1--RQ3 study \emph{how the medical decision is produced}, while RQ4 asks \emph{how the uncertainty accompanying that decision can determine whether it should be accepted or deferred}.

\section{Experimental Setup}
\label{sec:setup}

\begin{table*}[t]
\centering
\setlength{\tabcolsep}{4pt}
\renewcommand{\arraystretch}{1.13}

\resizebox{\textwidth}{!}{%
\begin{tabular}{@{}lll|lllll@{}}
\toprule
\textbf{Method} &
\textbf{Modality} &
\textbf{Formulation} &
\textbf{Backbone} &
\textbf{Decision} &
\textbf{AR decode?} &
\textbf{Learned head?} &
\textbf{Adaptation} \\
\midrule

Jev
& Text
& \textbf{--}
& Undisclosed
& Direct probabilistic
& No
& Undisclosed
& Proprietary \\

\midrule

AR-Gen
& Text + Image
& Fig.~\ref{fig:decision_formulations}(a)
& MedGemma / Qwen2.5-VL
& Generation
& Yes
& No
& None \\

AR-LL
& Text + Image
& Fig.~\ref{fig:decision_formulations}(b)
& MedGemma / Qwen2.5-VL
& Native label likelihood
& No
& No
& None \\

AR-Head
& Text + Image
& Fig.~\ref{fig:decision_formulations}(c)
& MedGemma / Qwen2.5-VL
& Learned direct scoring
& No
& Yes
& Head only \\

AR-Adapt
& Text + Image
& Fig.~\ref{fig:decision_formulations}(c)
& MedGemma / Qwen2.5-VL
& Learned direct scoring
& No
& Yes
& LoRA + head \\

NAR-Med
& Text + Image
& Fig.~\ref{fig:decision_formulations}(d)
& PubMedBERT + BiomedCLIP
& Learned direct scoring
& No
& Yes
& LoRA + head \\

\bottomrule
\end{tabular}%
}

\caption{
\textbf{Decision-model taxonomy used in Medical SysOne.}
Formulations (a)--(d) correspond to Fig.~\ref{fig:decision_formulations}.
The AR formulations are instantiated with both MedGemma and Qwen2.5-VL,
providing two backbone families for the same progression from generation to
native candidate scoring and learned direct decisions.
Jev provides an external System One reference.
}
\label{tab:cohorts}
\end{table*}
\begin{table*}[t]
\centering
\setlength{\tabcolsep}{3.5pt}
\renewcommand{\arraystretch}{1.13}

\resizebox{\textwidth}{!}{%
\begin{tabular}{@{}lllllllll@{}}
\toprule
\textbf{Dataset} &
\textbf{Input} &
\textbf{Domain / Source} &
\textbf{Answer format} &
\textbf{Question type} &
\textbf{Dataset scale} &
\textbf{Train} &
\textbf{Val} &
\textbf{Test} \\
\midrule

PubMedQA
& Text
& PubMed abstracts
& Yes / No / Maybe
& Research reasoning
& 1K expert-labeled
& 450
& 50
& 500 \\

MedQA
& Text
& USMLE
& 4 choices
& Clinical / exam
& 12.7K questions
& 10,178
& 1,272
& 1,273 \\

MedMCQA
& Text
& AIIMS / NEET-PG
& 4 choices
& Multi-subject exam
& 194K+ questions
& 182,822
& 4,183
& 6,150 \\

\midrule

VQA-RAD
& Image + Text
& Radiology / MedPix
& Open / closed
& Clinical visual QA
& 315 images / 3.5K QA
& 3,064
& --
& 451 \\

SLAKE
& Image + Text
& CT / MRI / X-ray
& Open / closed
& Visual + knowledge
& 642 images / 14K QA
& 9,849
& 2,109
& 2,070 \\

PathVQA
& Image + Text
& Pathology
& Open-ended
& Pathology visual QA
& 5.0K images / 32.8K QA
& 19,755
& 6,279
& 6,761 \\

PMC-VQA
& Image + Text
& Biomedical literature
& Diverse answers
& Biomedical visual QA
& 149K images / 227K QA
& 152,603
& 21,818
& 52,349 \\

\bottomrule
\end{tabular}%
}

\caption{
\textbf{Overview of the seven medical QA and VQA benchmarks used in our study.}
The datasets span text-only biomedical and clinical question answering as well
as multimodal reasoning over radiology, pathology, and broader biomedical
imagery.
}
\label{tab:dataset_stats}
\end{table*}

\textbf{Benchmarks.}
We evaluate across seven medical benchmarks spanning text-only and multimodal decision making. PubMedQA~\cite{jin2019pubmedqa}, MedQA~\cite{jin2020medqa}, and MedMCQA~\cite{pal2022medmcqa} form the text group, while VQA-RAD~\cite{lau2018vqarad}, SLAKE~\cite{liu2021slake}, PathVQA~\cite{he2021pathvqa}, and PMC-VQA~\cite{zhang2024pmcvqa} form the image group. Together, they cover biomedical knowledge, clinical and examination-style questions, radiology, pathology, and broader biomedical imagery. Table~\ref{tab:dataset_stats} summarizes their characteristics and prepared splits.

\textbf{Training.} All learned configurations use the same prepared data manifests with disjoint training, validation, calibration, and test partitions. AR-Head, AR-Adapt, and NAR-Med are each trained for \textbf{3 epochs} using AdamW, learning rate $2\times10^{-4}$, weight decay $0.01$, cosine scheduling with 10\% warmup, gradient clipping at $1.0$, balanced dataset sampling, and seed 42. AR-Head uses batch size 8 with gradient accumulation 8; AR-Adapt uses batch size 2 with accumulation 8; and NAR-Med uses batch size 8 with accumulation 4. The checkpoint with the highest validation macro accuracy is retained. Because each configuration is trained with one seed, the paired bootstrap intervals reported later characterize uncertainty over evaluated examples rather than training-run variability. \textbf{Please note:} Our goal is not to propose a new training recipe or maximize benchmark accuracy; minimal training is used only to instantiate the learned decision formulations needed to study how decision-specific learning changes bounded prediction and efficiency.

\textbf{Evaluation.} We characterize each decision formulation along two primary dimensions: \emph{predictive quality}, measured by decision accuracy, and \emph{inference efficiency}, measured by median (p50) latency. Results are reported per dataset together with modality-level macro averages. For the post-hoc analysis defined in Sec.~\ref{sec:posthoc-method}, we report accepted accuracy together with retained coverage to characterize the trade-off between answering more cases and making more selective decisions.

\section{Results}
\label{sec:results}

\begin{table*}[t]
\centering
\includegraphics[width=\textwidth]{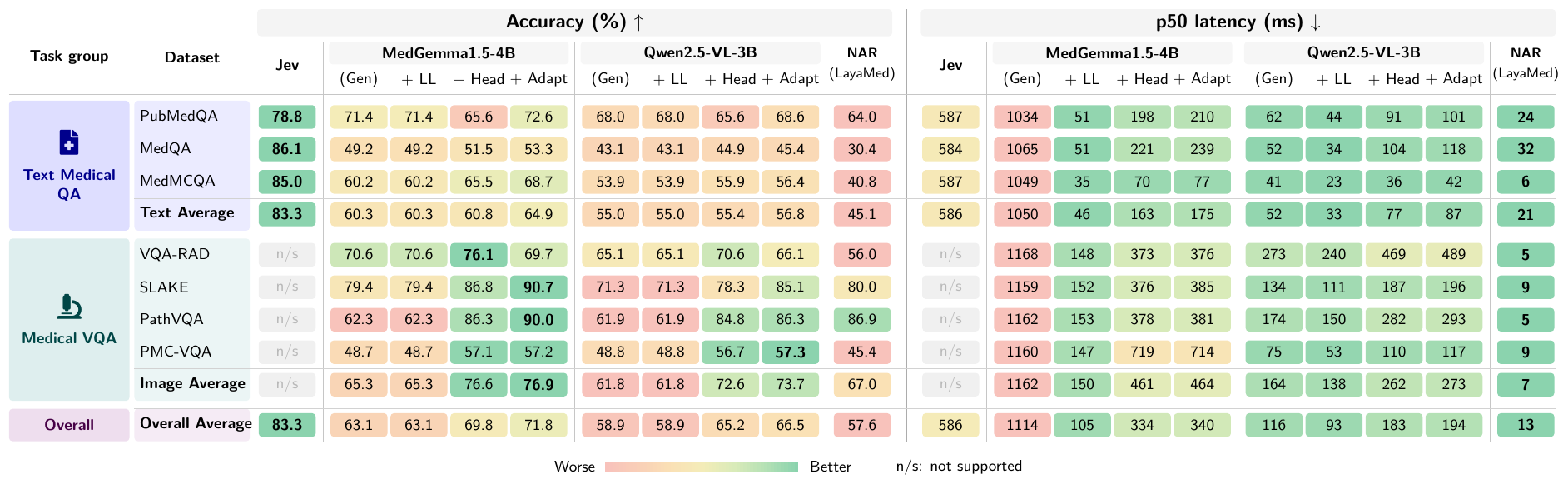}
\caption{\textbf{Accuracy--latency landscape.}
Accuracy and median p50 latency across the evaluated decision formulations.
Bold marks the best available value per dataset and metric; lower latency is better.}
\label{tab:sysone-landscape}
\end{table*}

\begin{figure*}[t]
\centering
\includegraphics[width=\textwidth]{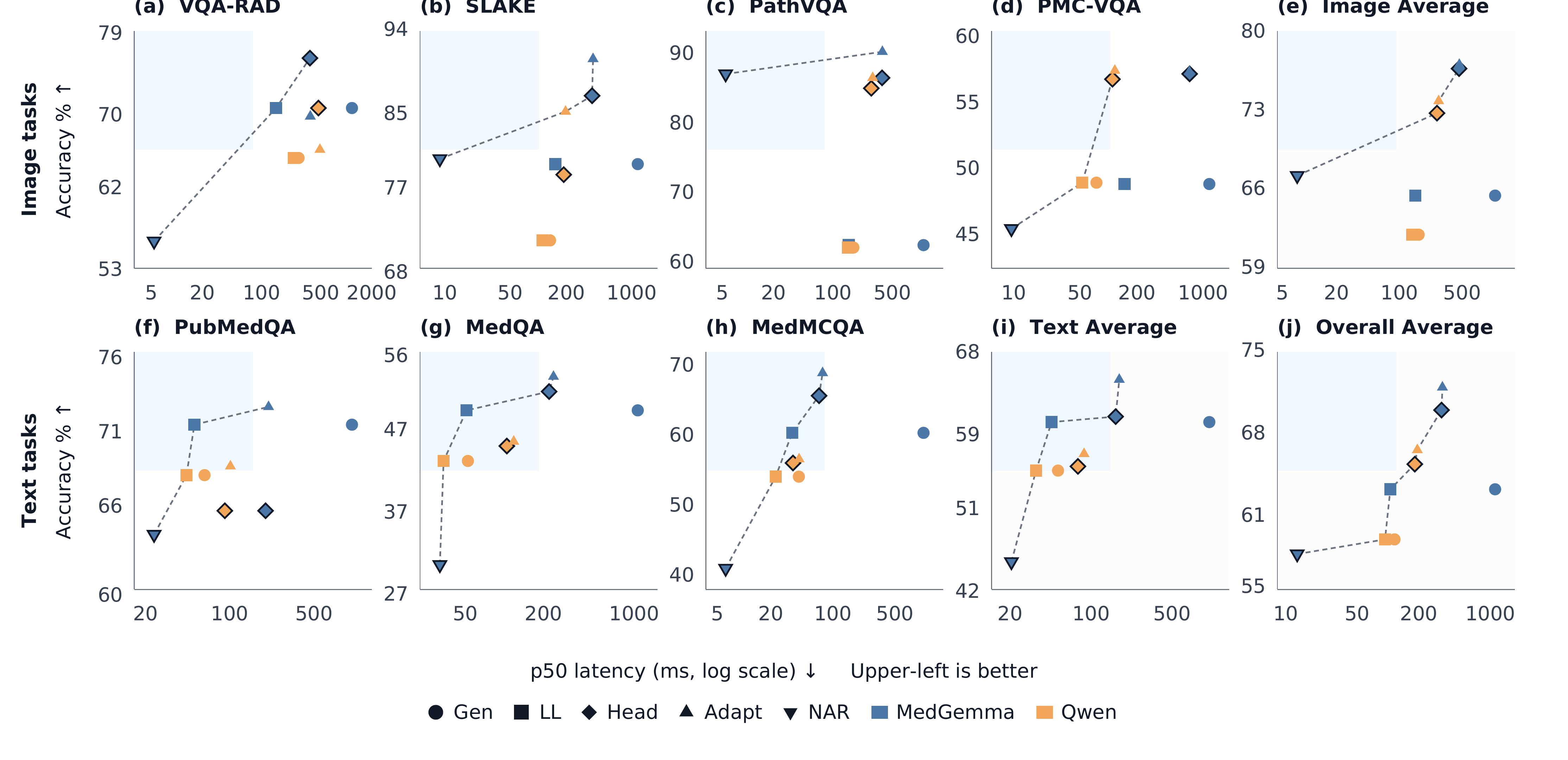}
\caption{\textbf{Accuracy--latency trade-offs.}
AR-LL preserves AR-Gen accuracy while reducing measured latency; learned and NAR formulations occupy different accuracy--efficiency operating points.}
\label{fig:accuracy_latency}
\end{figure*}

\subsection{What Is Gained by Removing Autoregressive Decoding?}
\label{sec:rq1}

\researchquestion[
AR-LL preserves AR-Gen decisions across both VLM families while substantially reducing decoding latency, making its main benefit computational rather than predictive.
]{Question 1}{
What is gained by replacing answer generation with direct candidate scoring?
}

\textbf{Removing generation preserves the observed decision.}
Across all seven benchmarks and both AR backbone families, AR-Gen and AR-LL obtain identical accuracy (Table~\ref{tab:sysone-landscape}): 63.1\% overall for MedGemma and 58.9\% for Qwen2.5-VL. Fig.~\ref{fig:error_overlap} further shows no matched examples on which the two interfaces differ in correctness. Under our prompts and candidate representation, sequential decoding therefore adds no observed predictive benefit over direct candidate readout.

\textbf{Its computational cost can nevertheless be substantial.}
For MedGemma, overall p50 latency falls from 1114\,ms to 105\,ms ($10.6\times$), with text tasks dropping from 1050\,ms to 46\,ms and image tasks from 1162\,ms to 150\,ms. Qwen starts from a much faster generative implementation, so the reduction is smaller (116\,ms to 93\,ms overall). Fig.~\ref{fig:accuracy_latency} thus shows the same qualitative effect for both backbones---a leftward latency shift with no change in accuracy---but at different scales.

For bounded decisions, AR-LL therefore removes the cost of expressing a choice through generation without changing the choice itself; the size of that benefit depends on the underlying inference implementation.

\subsection{When Does Learning the Decision Interface Help?}
\label{sec:rq2}

\researchquestion[
A learned decision head improves prediction most on multimodal tasks while remaining efficient relative to generation; further backbone adaptation adds smaller, task-dependent gains with little additional latency.
]{Question 2}{
When does a learned scoring head and backbone adaptation improve bounded decisions?
}

\begin{figure*}[t]
\centering

\begin{minipage}[t]{0.485\textwidth}
    \centering
    \includegraphics[
        width=\linewidth,
        trim=0 0 0 0,
        clip
    ]{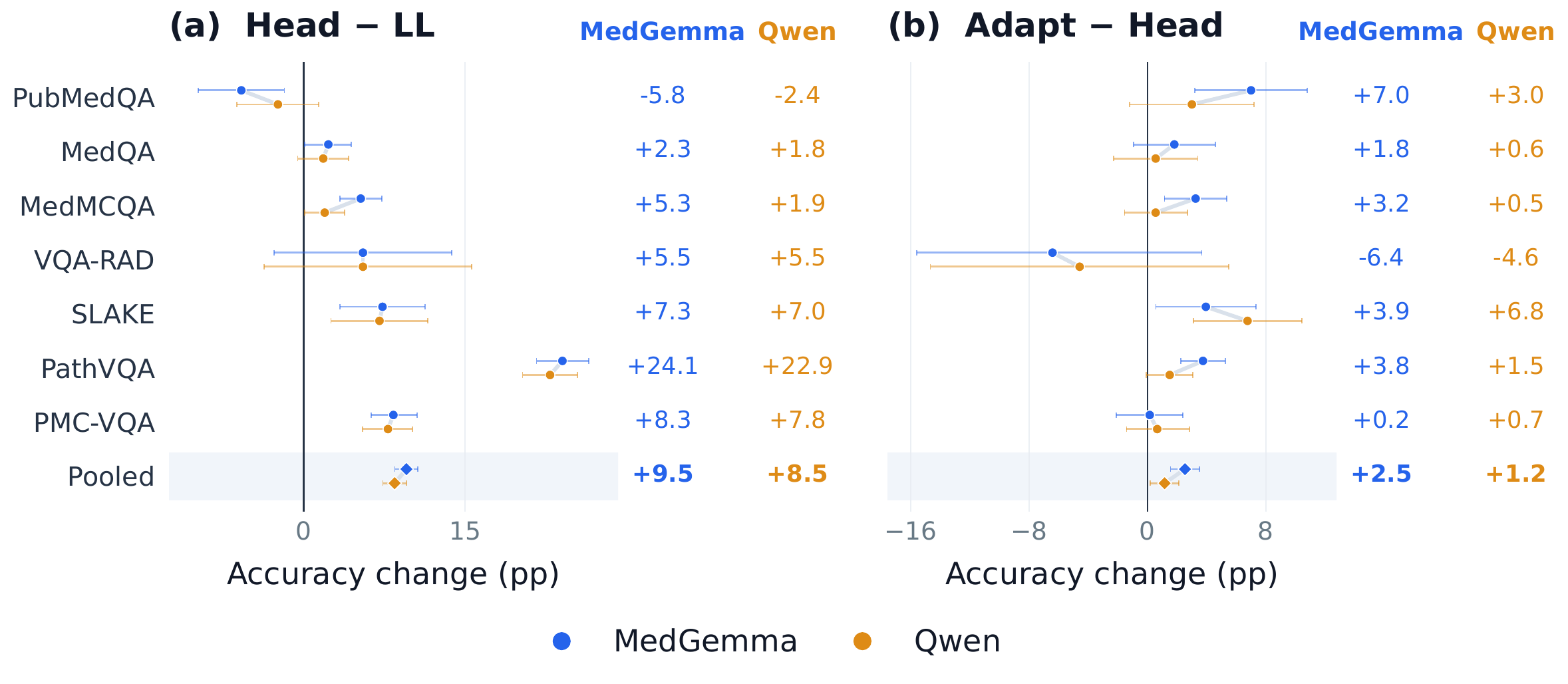}

    \captionof{figure}{
    \textbf{Paired accuracy effects.}
    Accuracy differences on matched examples; diamonds show pooled effects and whiskers 95\% paired bootstrap intervals.
    }
    \label{fig:paired_acc_effects}
\end{minipage}
\hfill
\begin{minipage}[t]{0.485\textwidth}
    \centering
    \includegraphics[
        width=\linewidth,
        trim=0 0 0 0,
        clip
    ]{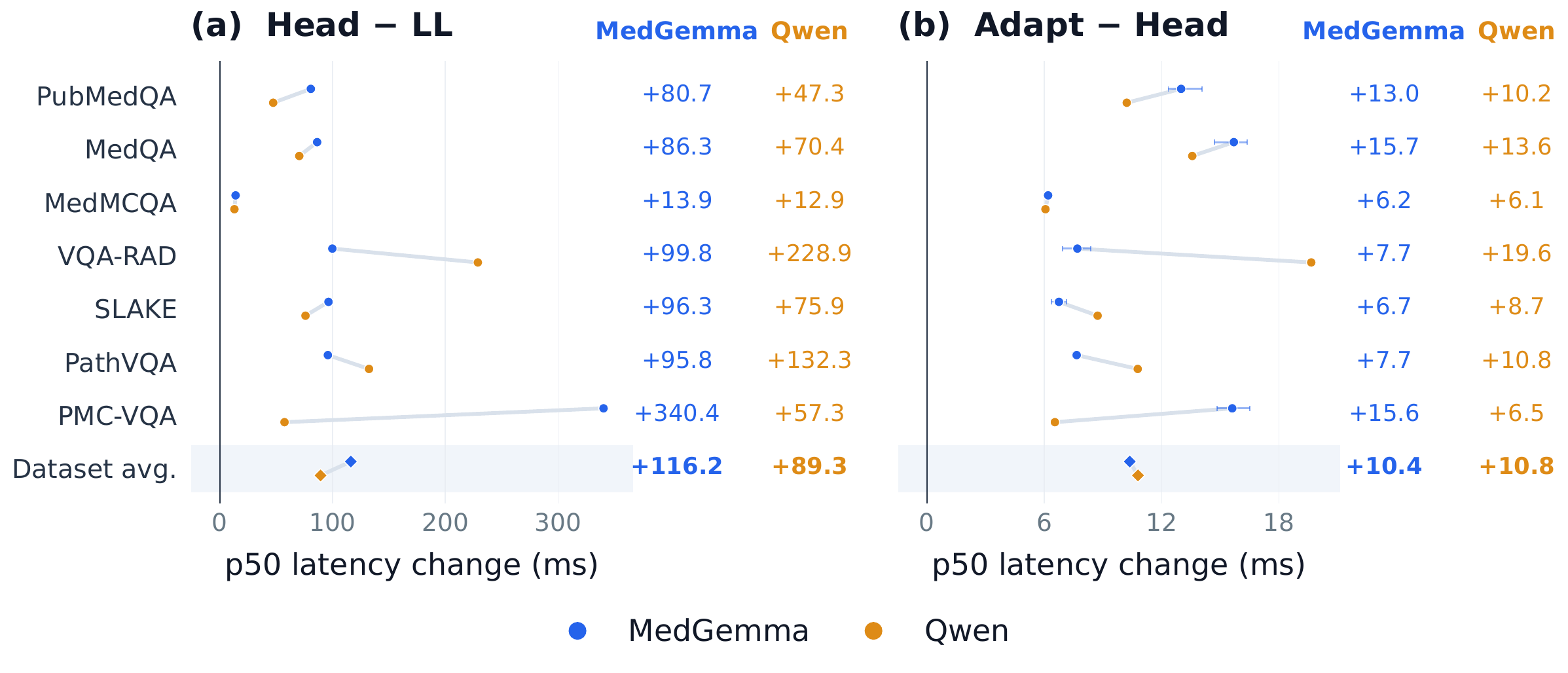}

    \captionof{figure}{
    \textbf{Paired latency effects.}
    p50 latency differences on matched examples; diamonds show pooled effects and whiskers 95\% paired bootstrap intervals.
    }
    \label{fig:paired_lat_effects}
\end{minipage}

\end{figure*}

\textbf{Learning the decision boundary helps primarily on image tasks.}
AR-Head raises overall accuracy from 63.1\% to 69.8\% for MedGemma and from 58.9\% to 65.2\% for Qwen. The gains are concentrated in vision: image averages improve by +11.3 and +10.8 points, whereas text averages change by only +0.5 and +0.4. PathVQA is the strongest example, improving from 62.3\% to 86.3\% with MedGemma and from 61.9\% to 84.8\% with Qwen. This repeated pattern across two backbones suggests that supervised candidate scoring is especially useful when visual and textual evidence must be combined.

\textbf{The gain is task dependent and comes with additional inference.}
Fig.~\ref{fig:paired_acc_effects} shows clear heterogeneity: PubMedQA, for example, drops under AR-Head for both backbones. At the same time, AR-Head increases p50 latency from 105\,ms to 334\,ms for MedGemma and from 93\,ms to 183\,ms for Qwen (Fig.~\ref{fig:paired_lat_effects}). The learned interface therefore changes the accuracy--efficiency operating point rather than dominating native likelihood scoring.

\textbf{Backbone adaptation adds a smaller second-stage effect.}
AR-Adapt improves overall accuracy from 69.8\% to 71.8\% for MedGemma and from 65.2\% to 66.5\% for Qwen with relatively modest added latency. Yet the effect remains nonuniform: adaptation benefits SLAKE and PathVQA but lowers VQA-RAD for both backbones. Thus, most of the predictive gain comes from learning the candidate decision itself; adapting the representation provides a smaller, task-specific refinement.

\begin{figure*}[t]
\centering

\begin{minipage}[t]{0.455\textwidth}
    \centering
    \includegraphics[
        width=\linewidth,
        trim=0 0 0 0,
        clip
    ]{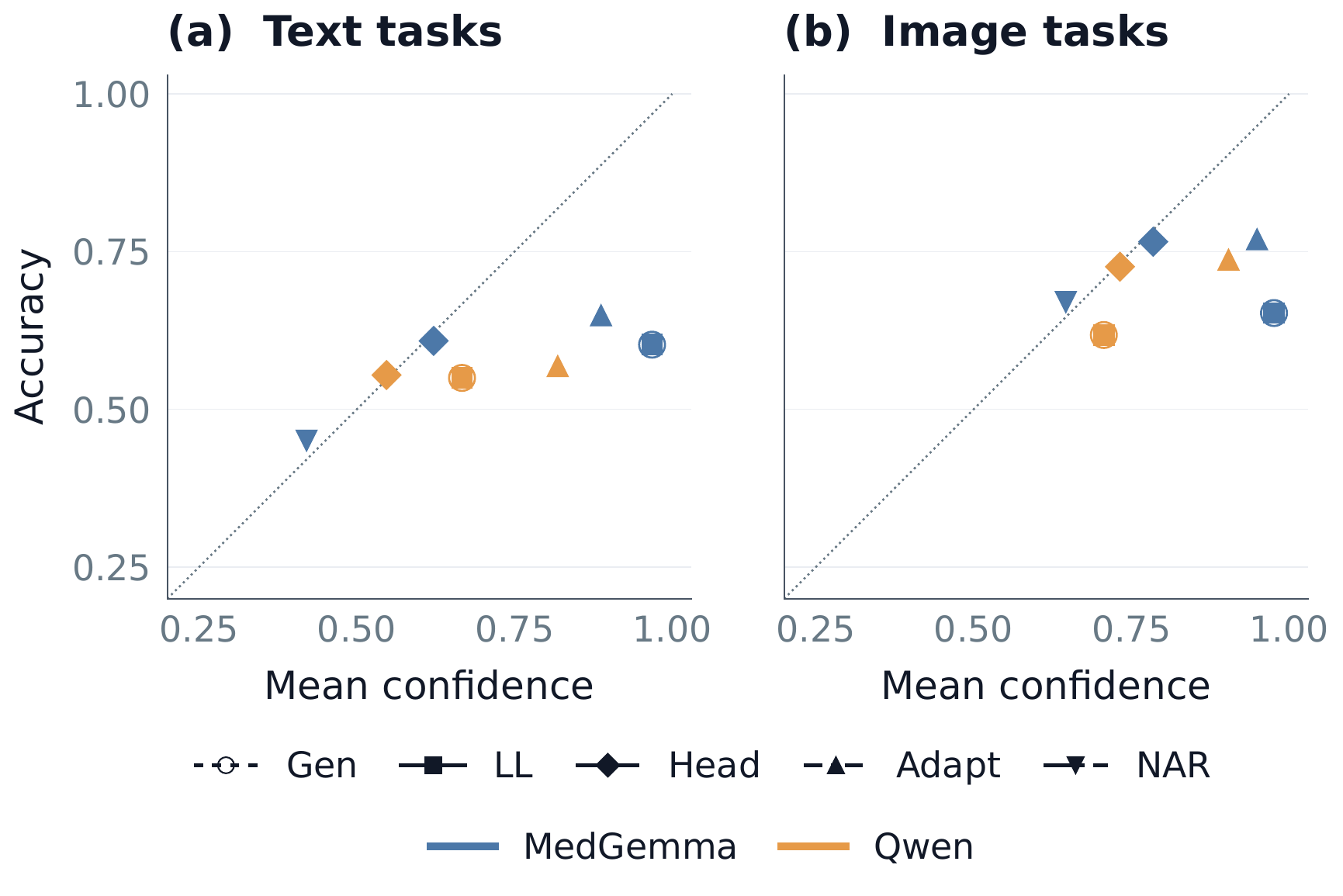}

    \captionof{figure}{
    \textbf{Confidence--accuracy alignment.}
    Mean confidence versus accuracy by modality; the diagonal denotes perfect mean alignment.
    }
    \label{fig:figure4_mean_confidence_accuracy}
\end{minipage}
\hfill
\begin{minipage}[t]{0.495\textwidth}
    \centering
    \includegraphics[
        width=\linewidth,
        trim=0 0 0 0,
        clip
    ]{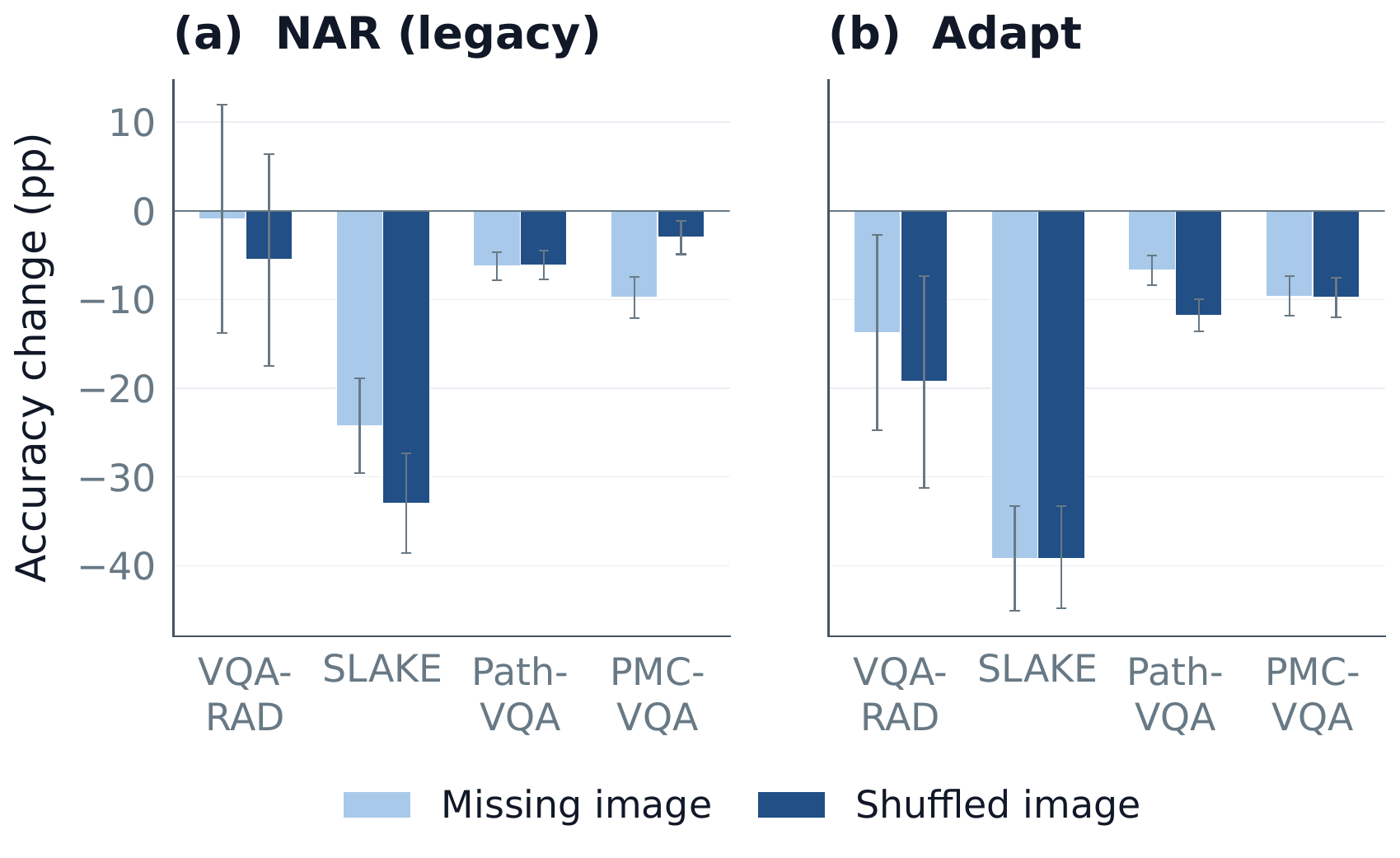}

    \captionof{figure}{
    \textbf{Visual dependence.}
    Accuracy change after removing or shuffling images relative to the correct-image condition; whiskers show 95\% paired bootstrap intervals.
    }
    \label{fig:visual_dependence_ablation}
\end{minipage}

\end{figure*}

\subsection{How Do AR- and NAR-Based Decision Systems Compare?}
\label{sec:rq3}

\researchquestion[
NAR-Med is the fastest formulation, but its accuracy, errors, and reliance on visual evidence vary strongly by task, revealing a broader system-level trade-off.
]{Question 3}{When are NAR decisions preferable to learned AR decisions?}

\begin{figure*}[t]
\centering
    \includegraphics[
        width=0.85\linewidth,
        trim=0 0 0 0,
        clip
    ]{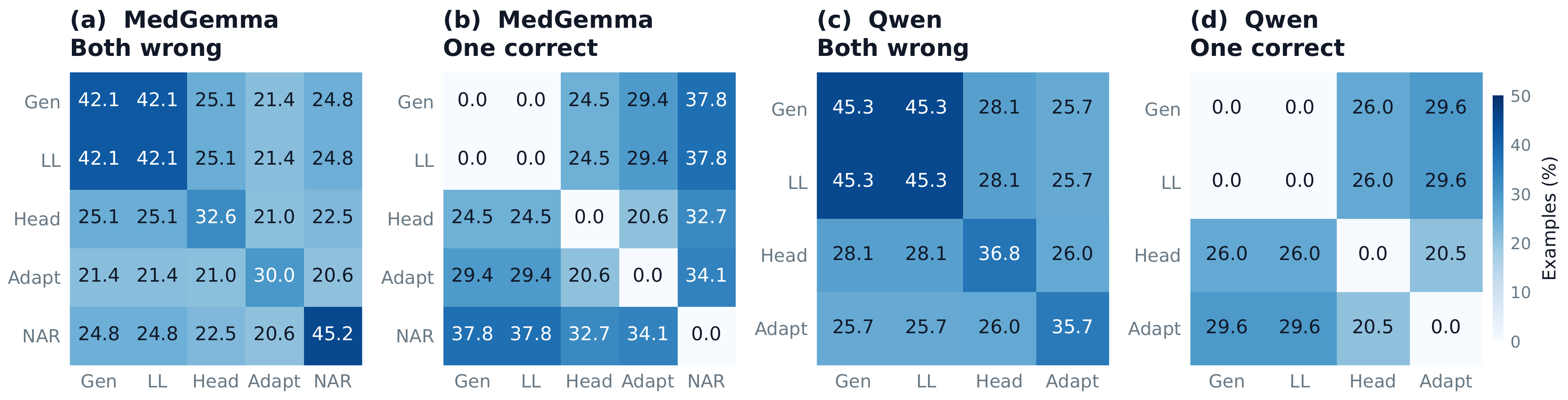}

    \caption{
    \textbf{Paired error overlap.}
    Fraction of matched examples where both methods are wrong or exactly one is correct.
    }
    \label{fig:error_overlap}
\end{figure*}

\textbf{NAR-Med defines the fastest operating point, but not the most accurate one.}
Its p50 latency is 21\,ms on text, 7\,ms on image tasks, and 13\,ms overall, lower than all evaluated AR formulations. Accuracy is more mixed: NAR-Med reaches 57.6\% overall, with a weak text average (45.1\%) but a stronger image average (67.0\%). It is competitive on PathVQA (86.9\%) and SLAKE (80.0\%), yet substantially weaker on VQA-RAD (56.0\%) and PMC-VQA (45.4\%). The AR--NAR comparison therefore represents a task-dependent system trade-off rather than a uniform accuracy-for-speed exchange.

\textbf{The formulations also solve different cases.}
Fig.~\ref{fig:error_overlap} shows complete overlap between AR-Gen and AR-LL, but substantially greater disagreement once learned AR interfaces or NAR-Med are introduced. The latter are therefore not merely shifted versions of the same predictor; they alter which examples are solved.

\textbf{Image-task accuracy does not necessarily imply visual dependence.}
Fig.~\ref{fig:visual_dependence_ablation} shows that removing or shuffling the image produces large drops on some datasets and much smaller changes on others; shuffled images can even be more damaging than missing images. A high VQA score therefore does not by itself establish that decisions are grounded in the intended medical image. Likewise, Fig.~\ref{fig:figure4_mean_confidence_accuracy} shows that higher accuracy does not guarantee better confidence alignment. AR and NAR systems thus differ simultaneously in efficiency, errors, evidence use, and uncertainty.

\begin{table*}[t]
\centering
\includegraphics[width=\textwidth]{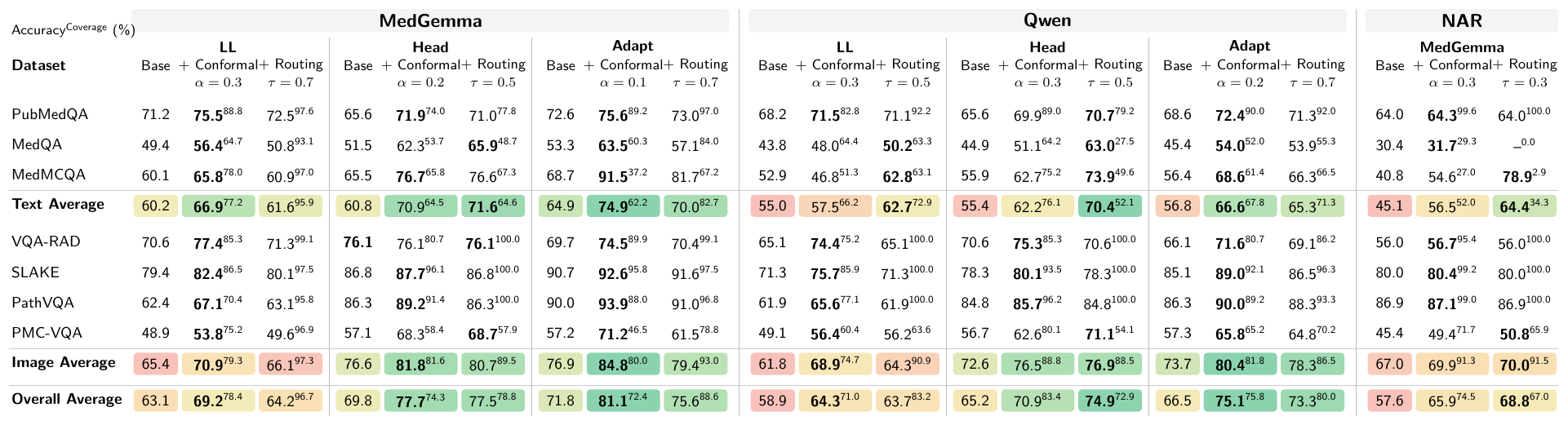}
\caption{\textbf{Post-hoc selective decision operating points.}
Accepted accuracy and coverage under the reported routing and conformal-singleton settings.
Superscripts denote abstention percentages; bold marks the highest accepted accuracy in each comparison, including ties.}
\label{tab:tta_accuracy_abstention}
\end{table*}

\begin{figure*}[t]
\centering
\includegraphics[width=0.85\textwidth]{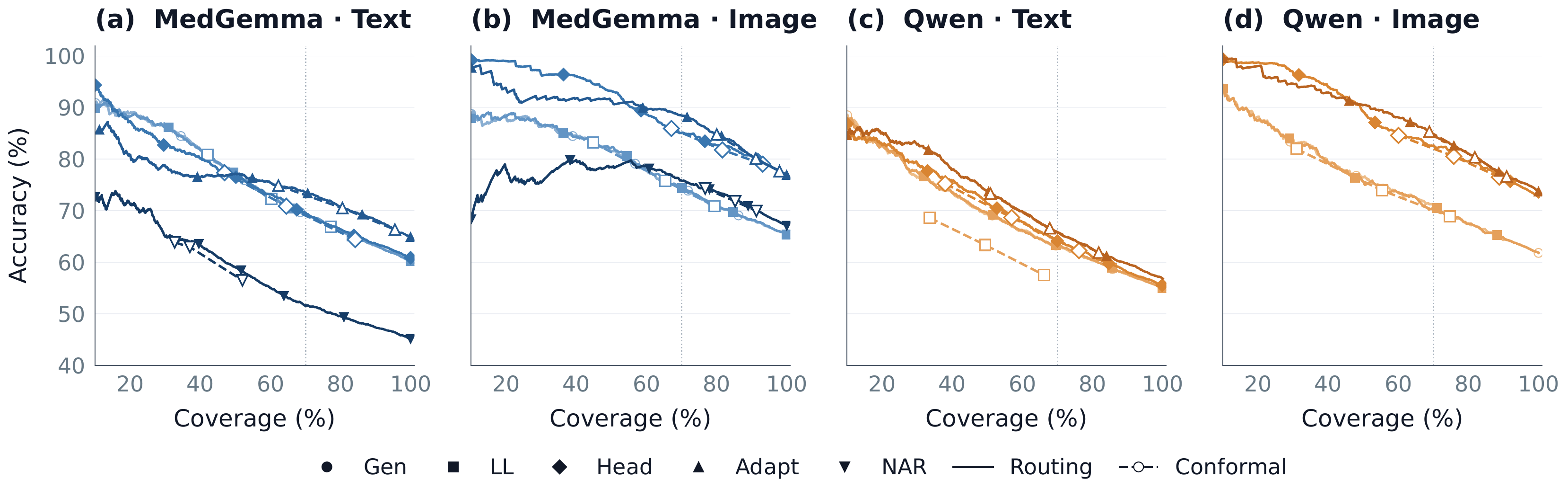}
\caption{\textbf{Accuracy--coverage trade-offs.}
Accepted accuracy as coverage varies under confidence routing and conformal singleton selection across backbones, modalities, and decision formulations.}
\label{fig:tta_accuracy_coverage}
\end{figure*}

\subsection{Can Post-hoc Decision Policies Improve a Fixed Decision Model?}
\label{sec:rq4}

\researchquestion[
Routing and conformal selection can improve accepted accuracy by deferring uncertain cases, but the benefit depends on the model and comes at reduced coverage.
]{Question 4}{
How can fixed decision distributions support more selective predictions?
}

\textbf{Confidence is useful for ranking which decisions to retain.}
Across Fig.~\ref{fig:tta_accuracy_coverage}, accepted accuracy generally rises as coverage falls, indicating that lower-confidence cases contain a disproportionate share of errors. The strength of this effect varies across backbones, modalities, and formulations, so models with similar full-coverage accuracy can behave quite differently once selective answering is introduced.

\textbf{Both routing and conformal selection can improve accepted accuracy.}
At the reported operating points (Table~\ref{tab:tta_accuracy_abstention}), MedGemma-Adapt rises from 71.8\% full-coverage accuracy to 81.1\% under conformal selection at 72.4\% coverage, while routing reaches 75.6\% at 88.6\% coverage. MedGemma-Head similarly reaches 77.7\% and 77.5\%; Qwen-Adapt rises from 66.5\% to 75.1\% and 73.3\%; and NAR-Med from 57.6\% to 65.9\% and 68.8\% under its reported conformal and routing settings.

\textbf{These are coverage trades, not improvements to the underlying predictor.}
The model and its full-set predictions remain fixed; higher accepted accuracy is obtained by answering fewer cases. Fig.~\ref{fig:tta_accuracy_coverage} further shows that neither policy dominates uniformly: useful operating points depend on how well each formulation's probability distribution separates correct from incorrect decisions.

Taken together, the results expose a sequence of distinct trade-offs. Removing decoding can preserve decisions while reducing cost; learning the decision interface can substantially improve multimodal accuracy; further adaptation and NAR modeling add task-dependent benefits; and the resulting probabilities can support selective answering when reduced coverage is acceptable.

\section{Conclusion}
\label{sec:conclusion}

We presented \textbf{Medical SysOne}, a controlled study of bounded medical decision making across seven QA and VQA benchmarks. Our results show that moving from generation to direct decisions is not a single improvement: native candidate scoring can preserve the observed decisions of autoregressive generation while reducing decoding cost, learned decision interfaces can substantially improve multimodal accuracy, and further adaptation or NAR modeling introduces additional task-dependent trade-offs. Direct candidate probabilities also enable selective answering, allowing models to improve accepted accuracy by deferring uncertain cases at the cost of coverage. Overall, the results suggest that System One medical reasoning is best viewed as a design space balancing prediction quality, efficiency, evidence use, and uncertainty rather than as one universally superior formulation.

\textbf{Limitations.}
Our study is limited to two relatively small AR VLM families and one NAR multimodal system. Because NAR-Med also changes its encoders and multimodal fusion, the AR--NAR comparison is system-level rather than a causal test of autoregression alone. Learned configurations are trained with one seed, and should therefore be interpreted as controlled decision formulations rather than task-specific state-of-the-art systems. The decision space is restricted to predefined candidates with single-token labels, and our benchmarks evaluate medical QA/VQA rather than real clinical deployment. Selective deferral is likewise evaluated as an accept/abstain policy, not as an end-to-end escalation workflow.

\textbf{Future Work.}
Future studies should test whether these findings persist across larger model families, alternative NAR designs, richer candidate spaces, and repeated training runs. A particularly promising direction is adaptive decision making: using fast direct prediction when the answer space is bounded and confidence is sufficient, while invoking additional reasoning, generation, or expert review only for cases that require it.

\bibliographystyle{assets/plainnat}
\bibliography{resources/main}

\end{document}